\documentclass[letterpaper,journal]{IEEEtran}
\usepackage{amsmath,amsfonts}
\usepackage{array}
\usepackage[caption=false,font=normalsize,labelfont=sf,textfont=sf]{subfig}
\usepackage{textcomp}
\usepackage{stfloats}
\usepackage{url}
\usepackage{verbatim}
\usepackage{graphicx}
\usepackage{cite}
\usepackage{xcolor} 
\usepackage{pifont}
\usepackage{booktabs}
\newcommand{\R}{\mathbb{R}}
\newcommand{\bp}{\boldsymbol{p}}
\newcommand{\bd}{\boldsymbol{d}}
\newcommand{\be}{\boldsymbol{e}}
\newcommand{\bn}{\boldsymbol{n}}
\newcommand{\bu}{\boldsymbol{u}}
\newcommand{\bc}{\boldsymbol{c}}
\newcommand{\bb}{\boldsymbol{b}}

\newcommand{\bx}{\boldsymbol{x}}
\newcommand{\ba}{\boldsymbol{a}}
\newcommand{\bA}{\boldsymbol{A}}
\newcommand{\bphi}{\boldsymbol{\phi}}
\newcommand{\bdelta}{\boldsymbol{\delta}}
\newcommand{\ours}{MRAS-WM}
\newcommand{\oursS}{MRAS-WM-S}

\newcommand{\fixedcorr}{Fixed correction}

\begin{document}

\title{MRAS-WM: Test-Time Adaptation of\\ Frozen World Models for\\ Predictive Action Selection}

\author{Taiyo Shimada and Takahiro Nozaki%
\thanks{This work has been submitted to the IEEE for possible publication.
Copyright may be transferred without notice, after which this version may no
longer be accessible.}%
\thanks{This work was supported by JST Moonshot R\&D Program Japan Grant Number JPMJMS263G. (Corresponding author: Takahiro Nozaki.)}%
\thanks{T. Shimada is with the School of Integrated Design Engineering, Graduate School of Science and Technology, Keio University, Yokohama 223-8522, Japan (e-mail: tshimada@sum.sd.keio.ac.jp).}%
\thanks{T. Nozaki is with the Department of System Design Engineering, Faculty of Science and Technology, Keio University, Yokohama 223-8522, Japan (e-mail: nozaki@sd.keio.ac.jp).}}

\markboth{Preprint submitted to IEEE Robotics and Automation Letters}%
{Shimada and Nozaki: MRAS-WM: Test-Time Adaptation of Frozen World Models}

\bstctlcite{IEEEexample:BSTcontrol}
\maketitle

\begin{abstract}
World models (WMs) predict the effects of actions. In predictive
action selection, as in generative predictive control (GPC), a
WM ranks a frozen policy's action candidates by predicted outcomes, and the
best is executed. Predictions err under a physics shift (changed friction or
mass distribution) and through model mismatch even under the training physics.
Both differ across candidates, so the ranking flips. We propose MRAS-WM, a test-time adaptation correcting WM
predictions from executed action chunks alone, without retraining,
exploration, or calibration. As in model reference adaptive systems (MRAS), the
real system is the reference and the frozen WM with a linear corrector the
adjustable model. Its parameters are shared across candidates and its
regressors depend on each candidate's contact geometry, so one executed
candidate corrects all candidates differently. In simulated pushing, it lowered
the ranking regret of GPC in all 30 conditions (by 38\%) and
out-ranked the same corrector calibrated offline, at nearly equal coverage. On a
UR3e with payload and friction changes, maximum coverage rose from 0.70
to 0.81, and more trials reached high coverage within the same time. Project page: \url{https://mras-wm.github.io/}
\end{abstract}


\section{Introduction}
\begin{figure*}[!t]
  \centering
  \includegraphics[width=0.90\textwidth]{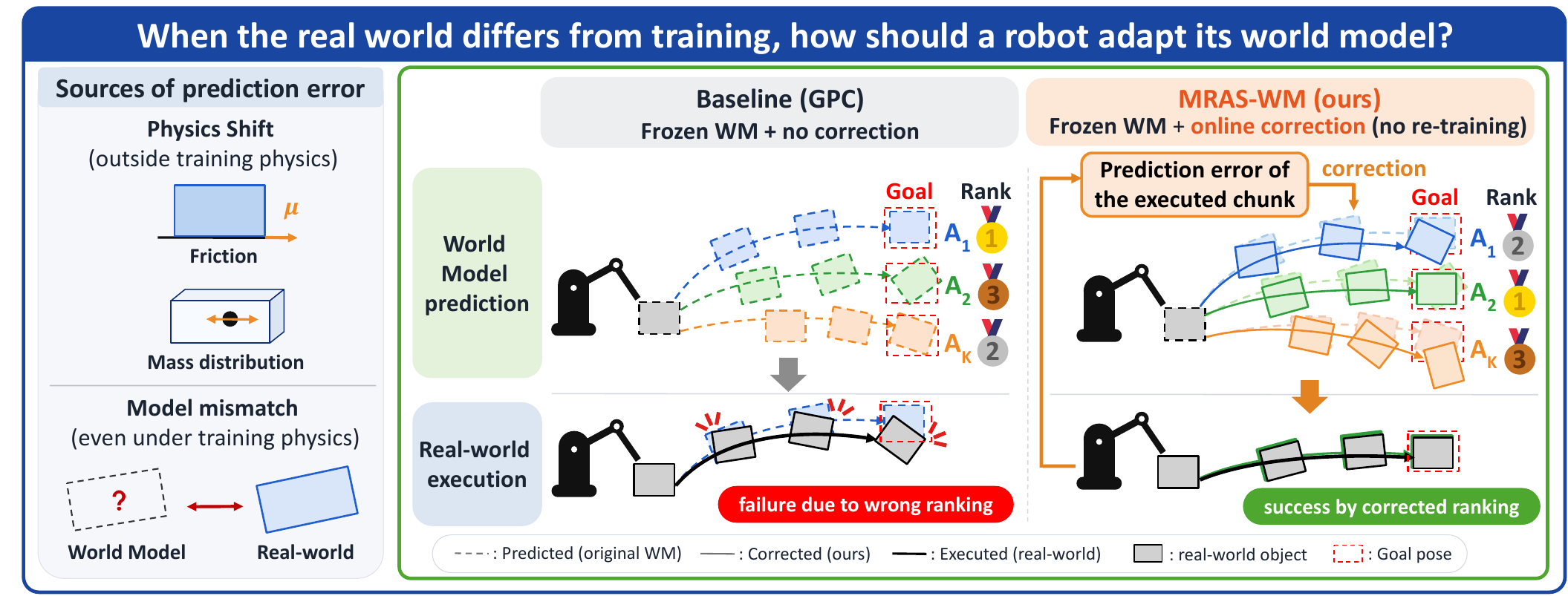}
  \caption{Concept of \ours{}. (Left) Two sources of prediction error. Under
  either, the ranking by the frozen WM differs from the true ranking. A
  correction identified from the executed chunk corrects all candidates without
  retraining. Illustration; the goal pose is drawn once per candidate.}
  \label{fig:teaser}
\end{figure*}

\IEEEPARstart{W}{orld} models (WMs) predict how the environment evolves under
candidate actions, so a robot can evaluate actions before executing
them~\cite{Finn2017,Hafner2019,Hafner2020,Hansen2024,Zhou2025}.
Combined with generative policies such as diffusion policies~\cite{Chi2025}, a
WM enables \emph{predictive action selection}: the policy proposes candidate
action sequences, the WM predicts their outcomes, and the best one is executed,
which improves a pretrained policy without retraining it~\cite{Qi2026,Nakamoto2024}.
Generative predictive control (GPC)~\cite{Qi2026} is a representative instance;
its variant GPC-RANK ranks the candidates of a frozen diffusion policy with an
action-conditioned WM.

The selection is only as good as the predictions. A WM mispredicts through model
mismatch even under the training physics, and more when the deployment differs
in physical properties, such as contact friction or mass distribution, which
cannot be seen: the robot learns them only by interacting with the object. Because the error
depends on how each candidate contacts the object, it changes the relative costs
of the candidates and the ranking fails (Fig.~\ref{fig:teaser}). The question is
how the outcomes of executed actions can improve the predictions for actions
that were not executed, without retraining any network. Fine-tuning the last layer of the WM online learned slowly in our evaluation; training under randomized
physics~\cite{Tobin2017,Peng2018} must anticipate the variations; calibration in
the target environment must be repeated for every condition; and feeding the
observed residual back to the WM state~\cite{An2026}, effective under visual
shifts, applies the same correction to all candidates.

Control engineering identifies such a deviation online from input--output data.
In a model reference adaptive system (MRAS) used for
identification~\cite{Landau1974}, the plant is the reference model and an
adjustable model is adapted until it reproduces the plant's output, and the
identified model is used for control as if exact~\cite{Astrom1983}.

\begin{figure*}[!t]
  \centering
  \includegraphics[width=\textwidth]{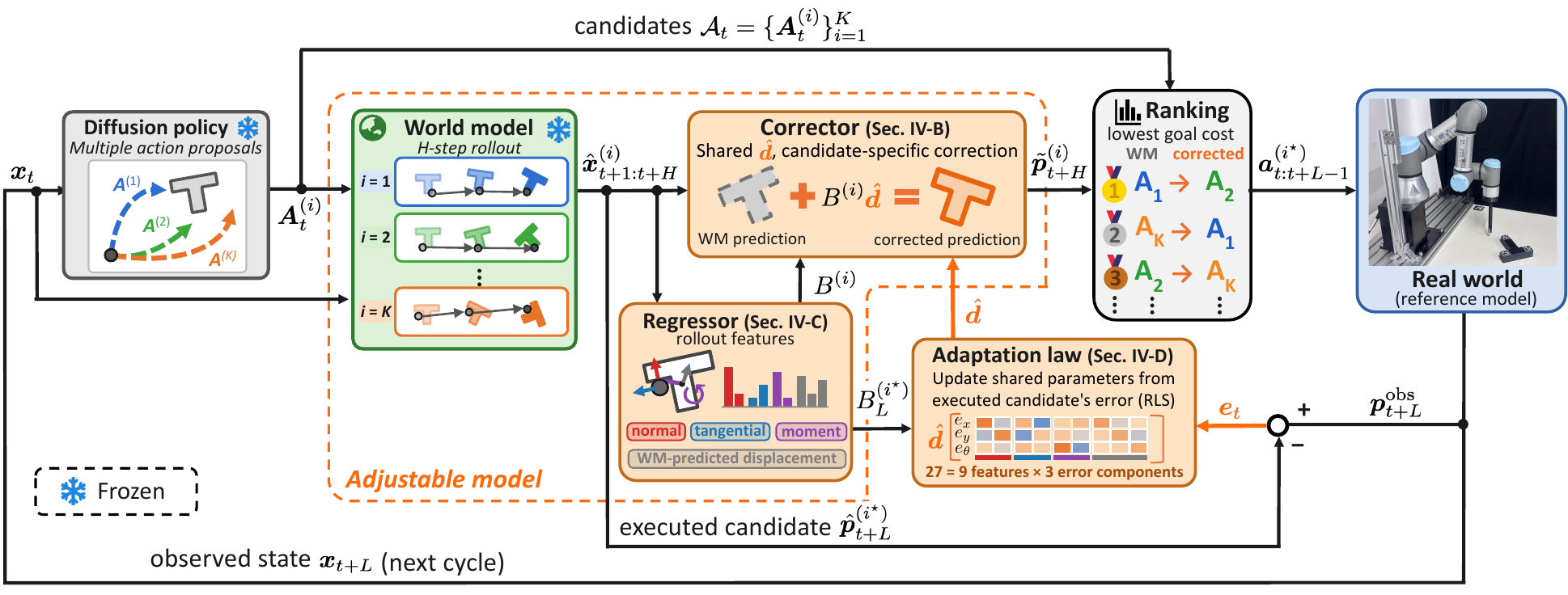}
  \caption{Architecture of \ours{}. The real world is the reference model; the frozen
  WM, regressor, and corrector form the adjustable model (dashed). For each of
  the $K$ candidates (three shown), the regressor computes contact features
  from the WM rollout (no force sensing), and the corrector implements
  Eq.~\eqref{eq:correct} with the shared $\hat{\bd}$ (time indices and $D^{-1}$
  omitted). The adaptation law updates $\hat{\bd}$ by RLS from the output error
  $\be_t$ of the executed candidate. Orange: proposed components; values are
  illustrative.}
  \label{fig:overview}
\end{figure*}

We transfer this structure to learned WMs
(Fig.~\ref{fig:overview}): the real system is the reference, the frozen WM
followed by a corrector is the adjustable model, and the executed action chunks
provide the output error, which contains both the model mismatch of the WM
under the nominal physics and the error added by a difference in physical
properties, a \emph{physics shift}. Only one candidate is
executed per cycle, but the ranking needs all of them. We therefore make the
corrector linear in a modest number of parameters shared by all candidates, with
regressors computed from the contact geometry and the predicted motion of each
candidate. The parameters identified from the executed candidate then correct
the unexecuted ones, and the correction still differs across candidates. The
adaptation uses only data from the task execution itself: no exploration or
calibration precedes deployment. We call the resulting method MRAS-WM. Our contributions are as follows.
\begin{itemize}
  \item We propose MRAS-WM, a test-time adaptation of frozen WMs for predictive
  action selection cast as an MRAS, in which parameters shared by all
  candidates and identified by recursive least squares (RLS) from the executed
  candidate correct every candidate through contact-geometric regressors.
  \item In simulated planar pushing, MRAS-WM is shown to lower the ranking
  regret of GPC in all 30 physics conditions, mostly by correcting the model
  mismatch of the WM, and, without calibration, to rank better than the
  same regressor calibrated offline, more so under larger shifts.
  \item On a UR3e robot under payload and friction changes, MRAS-WM is
  demonstrated to raise the maximum coverage of GPC from 0.70 to 0.81 and to
  bring more trials to high coverage within the same time.
\end{itemize}

\section{Related Work}
\textbf{World models for action selection.} Beyond planning in latent or state
spaces~\cite{Finn2017,Hafner2019,Hafner2020,Hansen2024,Zhou2025},
WMs rank the samples of frozen generative policies~\cite{Qi2026}, as value
functions steer them~\cite{Nakamoto2024}; the models stay frozen.
FeedbackWM~\cite{An2026} corrects the latent prediction with the observed
residual under visual shifts, equally for all candidates.

\textbf{Test-time adaptation of world models.} Recent work adapts latent WMs
during deployment from the transitions they observe, by gradient steps on parts
of the model inside the planning loop~\cite{Wang2026,Zhang2026} or on small
residuals around a frozen predictor~\cite{Soni2026}, including, concurrently
with our work, under center-of-mass (CoM) and friction shifts on a real
robot~\cite{Suliga2026}. These methods learn generic corrections in the latent
space by gradient descent. We instead identify a few parameters of an explicit,
contact-geometric error model of a state-based WM in closed form by RLS, without
an experimental comparison.

\textbf{Adapting learned dynamics.} In conventional robot control,
variable-impedance motion-copying systems improve adaptability to changes in
environmental conditions by exploiting identified mechanical
impedance~\cite{Nozaki2014}. \ours{} instead adapts the predicted outcomes of
candidate actions, not the impedance of the motion controller. Domain
randomization~\cite{Tobin2017,Peng2018} and adaptation
modules~\cite{Nagabandi2019,Kumar2021} prepare a model for physical variation at
training time, which requires anticipating it. Residual
models~\cite{Ajay2018,Zeng2019} learn corrections of analytical models, and
learning-based MPC learns a residual over states and actions
online~\cite{Hewing2020}, which helps only where data have been collected.
Closest in mechanism, linear coefficients on learned features are adapted
online by Bayesian or least-squares updates~\cite{Harrison2018,OConnell2022},
and in planar pushing a neural model has been combined with an analytical
parameter that alone is updated online~\cite{Gao2019}. We share this division
of labor; our regressors are contact-geometric features computed from the
rollout of each candidate, so the parameters identified from one executed
candidate change the ranking of all candidates, with the policy and the WM
unchanged.
In planar pushing, the motion depends on the contact friction and the pressure
distribution, summarized by the limit surface~\cite{Goyal1991,Lynch1992}, and
the CoM can be estimated by active pushing~\cite{Lynch1992}. We use contact
geometry only to build the regressors of the correction.

\textbf{Adaptive compensation and identification.} Disturbance-observer-based motion control
compensates for model uncertainties and disturbances, with design trade-offs
between performance and robustness~\cite{Sariyildiz2014,Sariyildiz2013}.
While such methods compensate at the control-input level, \ours{} corrects
model predictions at the action-selection level. MRAS~\cite{Landau1974} adapts an adjustable
model to a reference; with the plant as the reference it is an online
identifier.
With certainty equivalence it yields indirect adaptive
control~\cite{Astrom1983}, and RLS is the standard
adaptation law for linear-in-parameter models~\cite{Ljung1999}. We apply this
structure to the predictions of a learned WM in a sampling-based planner.

\section{Problem Formulation}
\label{sec:problem}

\subsection{Predictive Action Selection with Frozen Models}
Let $\bx_t$ denote the state at time $t$ (pusher position and object pose) and
$\ba_t$ the action (commanded pusher position).
At planning cycle $t$, a pretrained generative policy proposes $K$ candidate
action sequences $\mathcal{A}_t=\{\bA_t^{(i)}\}_{i=1}^{K}$ with
$\bA_t^{(i)}=(\ba_t^{(i)},\dots,\ba_{t+H-1}^{(i)})$, where $H$ is the prediction
horizon. A pretrained state WM $f_\omega$ rolls out each candidate,
\begin{equation}
  \hat{\bx}^{(i)}_{t+\tau+1}=f_\omega\big(\hat{\bx}^{(i)}_{t+\tau},\ba^{(i)}_{t+\tau}\big),\qquad
  \hat{\bx}^{(i)}_{t}=\bx_t ,
  \label{eq:rollout}
\end{equation}
and $\hat{\bp}^{(i)}_{t+\tau}=(\hat{\bb}^{(i)}_{t+\tau},\hat\theta^{(i)}_{t+\tau})$
denotes the predicted planar object pose (position and orientation).
GPC-RANK~\cite{Qi2026} executes the first $L\le H$ actions of
\begin{equation}
  i^\star_t=\arg\min_{i} J\big(\hat{\bp}^{(i)}_{t+H},\bp_g\big),
  \label{eq:rank}
\end{equation}
where $\bp_g$ is the goal pose and $J$ is the task cost, and then replans.
Neither the policy nor $f_\omega$ is updated during deployment.

\subsection{Physics Mismatch and Its Effect on Ranking}
The real system evolves as $\bx_{t+1}=F(\bx_t,\ba_t;\boldsymbol{\psi})$, where
$\boldsymbol{\psi}$ collects physical properties such as contact friction and mass
distribution. These properties are not observable from the object's appearance
and may differ from the nominal properties $\boldsymbol{\psi}_0$ of the training
data; we call such a difference a physics shift. Moreover, $f_\omega$
approximates $F(\cdot;\boldsymbol{\psi}_0)$ imperfectly even for the nominal properties. After an executed chunk, the observable output error is
\begin{equation}
  \be_t = D\big(\bp^{\mathrm{obs}}_{t+L}\ominus\hat{\bp}^{(i^\star_t)}_{t+L}\big),
  \qquad D=\mathrm{diag}(1,1,\rho),
  \label{eq:error}
\end{equation}
where $\ominus$ wraps the angular difference to $(-\pi,\pi]$ and $\rho$ scales
radians to a magnitude comparable to the position error ($\rho=60$~px/rad).
This error has two parts: a \emph{model mismatch} that the learned WM shows
already under $\boldsymbol{\psi}_0$, from finite data and function
approximation, and an error that the physics shift adds when the properties
differ from $\boldsymbol{\psi}_0$ and differs across candidates; \ours{}
identifies both with one vector.

Prediction error matters only insofar as it changes the ranking~\eqref{eq:rank}.
For evaluation, let $\bp^{\mathrm{RW},(i)}_{t+H}$ be the pose obtained by
executing candidate $i$ from the same state in the real environment, so that
$\bp^{\mathrm{obs}}_{t+L}=\bp^{\mathrm{RW},(i^\star_t)}_{t+L}$. The
ranking regret
\begin{equation}
  \mathcal{R}_t = J\big(\bp^{\mathrm{RW},(i^\star_t)}_{t+H},\bp_g\big)
                - \min_i J\big(\bp^{\mathrm{RW},(i)}_{t+H},\bp_g\big)
  \label{eq:regret}
\end{equation}
measures the cost lost by mis-ranking. Unexecuted outcomes
serve only for evaluation.

\textbf{Objective.} Reduce the ranking regret under unknown $\boldsymbol{\psi}$ by
correcting the predictions of the frozen WM, using only the outcomes of executed
chunks and no data or calibration from the deployment environment. Since a
correction that is the same for all candidates cannot represent how a shift
affects each candidate, the correction must depend on the candidate.

\section{MRAS-Based Correction of a Frozen World Model}
\label{sec:method}

\subsection{Overview}
Following MRAS for identification~\cite{Landau1974}, the real system is the
reference model and the adjustable model is the frozen WM followed by a
parametric corrector with parameters $\bd$, whose adaptation
law drives the output error~\eqref{eq:error} toward zero
(Fig.~\ref{fig:overview}). As in a series-parallel (equation-error) structure, every
rollout starts from the measured state, not from the model's own output. The planner ranks the candidates with the current
estimate as if it were exact, which makes the closed loop an indirect adaptive
scheme with certainty equivalence~\cite{Astrom1983}. The adaptation acts on the
predictor; the policy, the WM, and the executed actions are unchanged.

\subsection{Linear-in-Parameter Prediction Error Model}
We model the terminal prediction error of candidate $i$ as
\begin{equation}
  D\big(\bp^{\mathrm{RW},(i)}_{t+h}\ominus\hat{\bp}^{(i)}_{t+h}\big)
  = B^{(i)}_h\,\bd + \boldsymbol{\epsilon}^{(i)}_t ,
  \label{eq:errmodel}
\end{equation}
where $B^{(i)}_h\in\R^{3\times m}$ is a regressor computed from the nominal
rollout of candidate $i$ up to step $h$, $\bd\in\R^m$ is a parameter vector
shared by all candidates, and $\boldsymbol{\epsilon}$ is the unmodeled residual. The
corrected terminal prediction used for ranking is
\begin{equation}
  \tilde{\bp}^{(i)}_{t+H}=\hat{\bp}^{(i)}_{t+H}+D^{-1}B^{(i)}_H\,\hat{\bd}_t .
  \label{eq:correct}
\end{equation}
Only the terminal pose is corrected. Because $B^{(i)}$ differs across
candidates, a single $\hat{\bd}$ changes their relative costs. The parameters
are identified on the $L$ executed steps and applied at the horizon $H$; since
the features are sums over the rollout and grow with $h$ as the error does, a
common $\bd$ is a first-order approximation, which is checked in
Sec.~\ref{sec:res_switch}. The real environment enters only through
$\hat{\bd}$.

\subsection{Regressors}
\label{sec:regressors}
The regressor summarizes how the predicted rollout of a candidate pushes the
object. At each predicted step $\tau$ we find the point $\bc_\tau$ of the object
closest to the disc pusher (radius $r_p$), the outward normal $\bn_\tau$, and
the surface gap $\gamma_\tau$, and weight the step by
$w_\tau=\mathrm{clip}\big((8-\gamma_\tau)/8,0,1\big)$, which is one at contact and
zero beyond 8~px. From the pusher displacement $\bu_\tau$ we form its \emph{normal motion}
$\bu_{n,\tau}=w_\tau\max(0,-\bu_\tau^{\top}\bn_\tau)(-\bn_\tau)$ into the surface and
its \emph{tangential motion} $w_\tau\bu_{s,\tau}$ along it. Summing over the rollout gives the normal- and
tangential-motion features $\bphi_n,\bphi_s\in\R^2$ and their moments about the
body origin,
$\phi_{r,n}=\frac{1}{\rho}\sum_\tau\boldsymbol r_\tau\times\bu_{n,\tau}$
and $\phi_{r,s}$, with the lever arm $\boldsymbol r_\tau=\bc_\tau-\bb_\tau$. We
add the displacement predicted by the WM itself,
$\bphi_m=(\hat{\bb}_{t+h}-\hat{\bb}_t,\,\rho\,\mathrm{wrap}(\hat\theta_{t+h}-\hat\theta_t))$,
and divide each of the nine features by its root-mean-square $s_j$ over nominal WM
rollouts. All are kinematic proxies; no force is measured.
Friction mainly changes the effect of the tangential motion, the CoM that of
the moments. The vector features and the error~\eqref{eq:error} are
expressed in the world frame.

\textbf{\ours} maps the nine scaled features $\bar{\bphi}$ to each
component ($x$, $y$, $\rho\theta$) of the error~\eqref{eq:error} without constraints:
\begin{equation}
  B^{(i)}_h=I_3\otimes\bar{\bphi}^{(i)\top}_h\in\R^{3\times 27}.
  \label{eq:basis_u}
\end{equation}

\textbf{\oursS} imposes the mechanics of pushing: normal and tangential motion enter
only the translation, with coefficients shared by $x$ and $y$, the moments enter
only the rotation, and $\bphi_m$ is omitted. The object rotates about its rotation
center $\bdelta$ rather than the body origin: the CoM in our simulator, or the
center of friction in quasi-static pushing~\cite{Goyal1991,Lynch1992}. By the
bilinearity of the cross product, measuring the lever arm from $\bdelta$ changes
the moment feature to $\phi_{r,n}-\bdelta^{\top}\bphi_c$ with
$\phi_{c,j}=\frac{1}{\rho}\sum_\tau(R(\theta_\tau)\boldsymbol e_j)\times\bu_{n,\tau}$,
$j\in\{x,y\}$. The shift thus enters exactly linearly and adds two columns:
\begin{equation}
  B^{(i)}_h=
  \begin{bmatrix}
    \bar\phi_{n,x} & \bar\phi_{s,x} & 0 & 0 & 0 & 0\\[1pt]
    \bar\phi_{n,y} & \bar\phi_{s,y} & 0 & 0 & 0 & 0\\[1pt]
    0 & 0 & \bar\phi_{r,n} & \bar\phi_{r,s} & \bar\phi_{c,x} & \bar\phi_{c,y}
  \end{bmatrix}.
  \label{eq:basis}
\end{equation}
We call the first four columns the contact basis and the last two the
rotation-center (RC) terms.

\begin{figure}[!t]
  \centering
  \subfloat[]{\includegraphics[height=4.4cm]{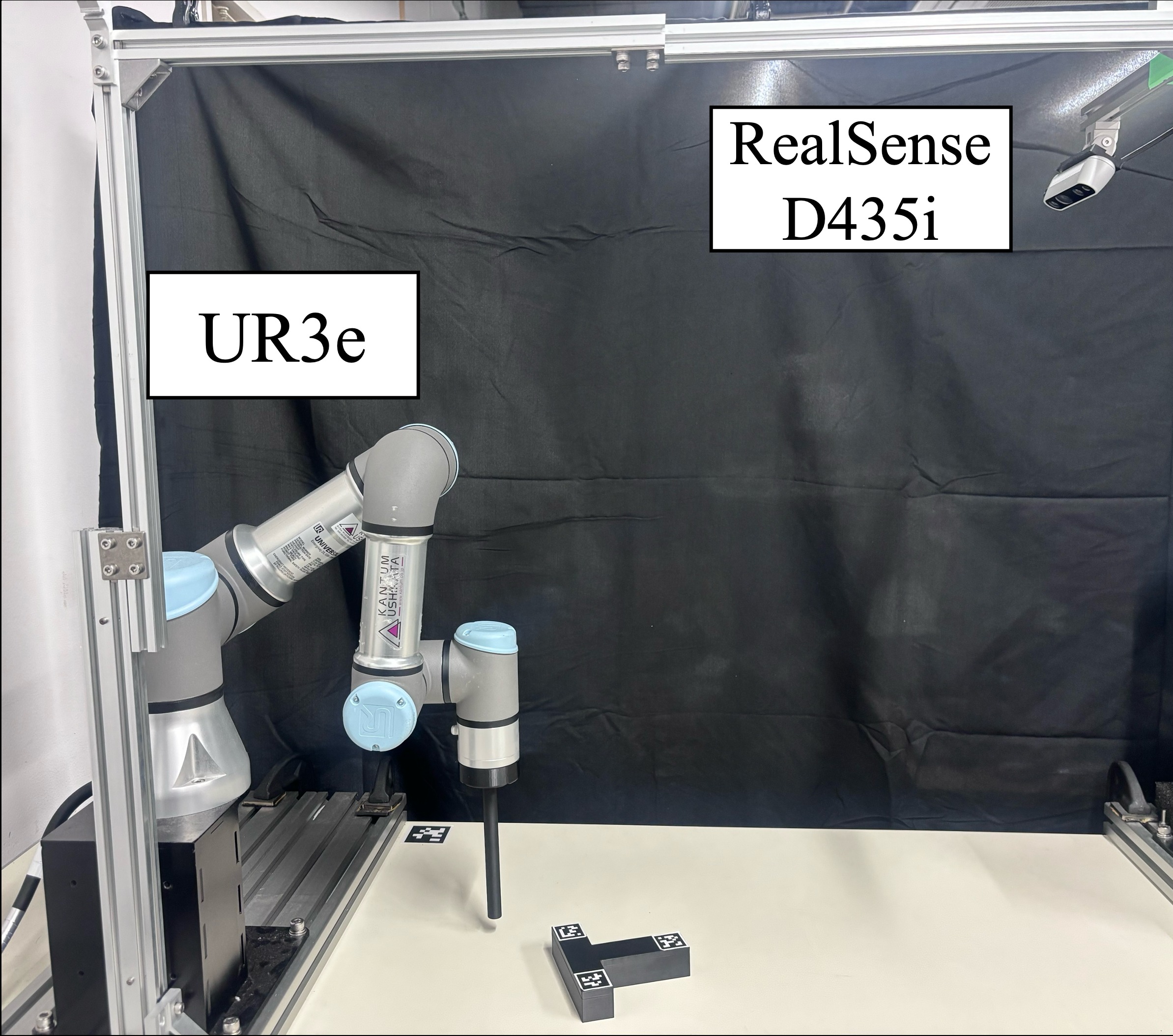}}\hspace{2mm}%
  \begin{minipage}[b]{3.55cm}\raggedright
  \subfloat[]{\makebox[1.85cm][l]{\includegraphics[width=3.45cm]{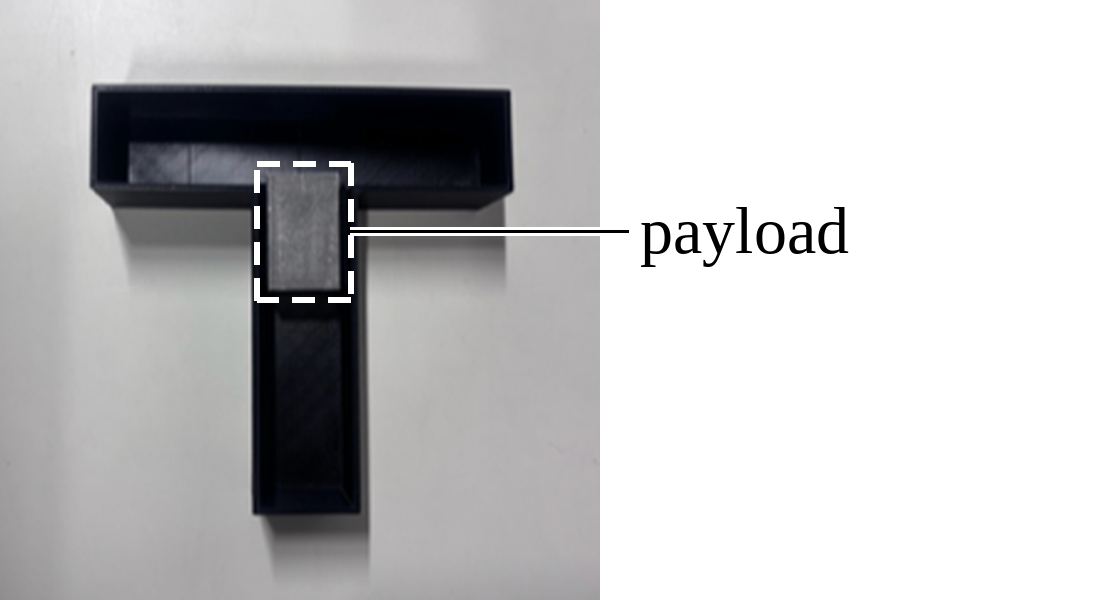}}}\\[-1pt]
  \subfloat[]{\makebox[1.85cm][l]{\includegraphics[width=3.45cm]{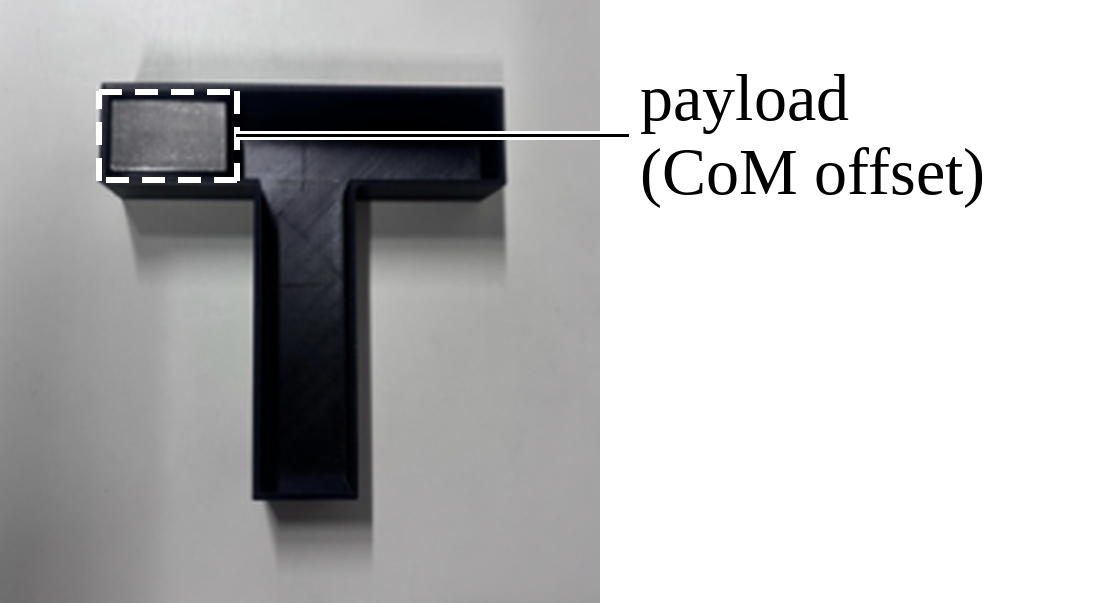}}}
  \end{minipage}
  \caption{Real-robot setup: (a)~UR3e and T block; payload at (b)~the nominal and
  (c)~the offset position.}
  \label{fig:real_setup}
\end{figure}

\subsection{Adaptation Law}
After a chunk of $L$ actions has been executed, the output error $\be_t$
in~\eqref{eq:error} and the regressor $B_t:=B^{(i^\star_t)}_L$ of the executed
candidate update the estimate by RLS with forgetting
factor $\lambda\in(0,1]$:
\begin{align}
  S_t &= B_t P_t B_t^{\top} + \lambda\sigma^2 I_3, \label{eq:rls1}\\
  K_t &= P_t B_t^{\top} S_t^{-1}, \label{eq:rls2}\\
  \hat{\bd}_{t+1} &= \hat{\bd}_t + K_t\big(\be_t - B_t\hat{\bd}_t\big), \label{eq:rls3}\\
  P_{t+1} &= \lambda^{-1}\big(P_t - K_t B_t P_t\big), \label{eq:rls4}
\end{align}
where $\sigma^2$ is the output-noise variance; $\lambda<1$ discounts past data
geometrically. The estimator starts from $\hat{\bd}_0=\boldsymbol{0}$ and
$P_0=\alpha I$ and is \emph{never reset}: $(\hat{\bd},P)$ is carried across
cycles and episodes. Only the executed candidate contributes, and the update is
skipped when the chunk is interrupted. Because~\eqref{eq:errmodel} is linear in
$\bd$, for a selection rule that does not depend on $\hat{\bd}$ and persistently
exciting regressors, the estimate with $\lambda=1$ converges to the
least-squares fit of the error model~\cite{Ljung1999}, and forgetting trades
variance for tracking~\cite{Ljung1990}. In closed loop the selected candidate,
and hence the excitation, depends on $\hat{\bd}$; we claim no guarantee here
and check the excitation empirically.

\subsection{Reading Out the Rotation Center}
\label{sec:readout}
The rotation-center terms of \oursS{} admit a physical read-out, used only as
a diagnostic. Model the rotational response of the real system and of the WM as
$g(\phi_{r,n}-\bdelta^{\top}\bphi_c)$ and
$g_0(\phi_{r,n}-\bdelta_{\mathrm{nom}}^{\top}\bphi_c)$, with rotation centers
$\bdelta$, $\bdelta_{\mathrm{nom}}$ and gains $g$, $g_0$. With $c_j=\hat
d_j/s_j$ and $\hat g=g_0+c_{rn}$, the coefficients $c_{rn}$ of $\phi_{r,n}$ and
$\boldsymbol{c}_c$ of $\bphi_c$ give
\begin{equation}
  \hat{\bdelta}-\bdelta_{\mathrm{nom}}=-\big(\boldsymbol{c}_c+c_{rn}\bdelta_{\mathrm{nom}}\big)/\hat g ,
  \label{eq:readout_shift}
\end{equation}
whose direction depends only on the online estimate when $\hat g>0$; $g_0$ is
regressed from the WM's own predictions. The rotation center equals the CoM in
our simulator, but not in general.

\section{Experimental Setup}
\label{sec:setup}

\begin{table*}[!t]
\caption{Results on the Test Set\label{tab:test}}
\centering
\footnotesize\setlength{\tabcolsep}{3.4pt}
\begin{tabular}{llcccccc}
\hline
& & & & & \multicolumn{3}{c}{\ours{} $-$ method} \\
\cline{6-8}
& Method & Regret$\downarrow$ & Max cov.$\uparrow$ & Time-avg.$\uparrow$ & $\Delta$Regret & $\Delta$Max cov. & $\Delta$Time-avg. \\
\hline
No correction & GPC & 0.612 & 0.704 & 0.324 & $-0.236^*$ [$-0.250$, $-0.221$] & $+0.059^*$ [$+0.052$, $+0.066$] & $+0.064^*$ \\
\hline
Generic & Constant offset & 0.612 & 0.706 & 0.325 & $-0.235^*$ [$-0.249$, $-0.221$] & $+0.057^*$ [$+0.050$, $+0.064$] & $+0.064^*$ \\
 & WM fine-tuning & 0.550 & 0.712 & 0.329 & $-0.174^*$ [$-0.184$, $-0.162$] & $+0.051^*$ [$+0.045$, $+0.058$] & $+0.059^*$ \\
\hline
Calibrated & \fixedcorr{} (4 par.) & 0.484 & 0.755 & 0.360 & $-0.107^*$ [$-0.121$, $-0.092$] & $+0.008^*$ [$+0.003$, $+0.014$] & $+0.028^*$ \\
 & \fixedcorr{} (27 par.) & 0.409 & \textbf{0.773} & 0.386 & $-0.032^*$ [$-0.047$, $-0.017$] & $-0.010^*$ [$-0.016$, $-0.004$] & $+0.002$ \\
\hline
Online, & Displacement regr.\ (9 par.) & 0.612 & 0.700 & 0.321 & $-0.235^*$ [$-0.251$, $-0.220$] & $+0.063^*$ [$+0.056$, $+0.071$] & $+0.067^*$ \\
generic regr. & Kinematic regr.\ (27 par.) & 0.608 & 0.692 & 0.314 & $-0.232^*$ [$-0.245$, $-0.217$] & $+0.071^*$ [$+0.063$, $+0.078$] & $+0.074^*$ \\
\hline
Online & \oursS{} (6 par.) & 0.448 & 0.752 & 0.365 & $-0.071^*$ [$-0.077$, $-0.065$] & $+0.011^*$ [$+0.006$, $+0.016$] & $+0.023^*$ \\
 & \ours{} (27 par.) & \textbf{0.377} & 0.763 & \textbf{0.388} & -- & -- & -- \\
\hline
\end{tabular}
\par\vspace{2pt}
\parbox{\textwidth}{\footnotesize 30 conditions $\times$ 160 episodes. $\Delta$ = \ours{} $-$ method: a negative
$\Delta$Regret and a positive $\Delta$Max cov.\ or $\Delta$Time-avg.\ favor \ours{}; Time-avg.: coverage averaged over the episode; brackets: 95\% CIs over conditions; $^*$: CI excludes 0. Online methods start from
zero and are never reset; calibrated ones are fixed after nominal calibration.}
\end{table*}

\subsection{Simulation Environment}
The Push-T task in Pymunk~6.6.2 is used, with a T-shaped object and a disc
pusher ($r_p=15$~px), simulated at 100~Hz and controlled at 10~Hz. The
simulator resets all velocities at every substep, so the object moves only
while it is pushed. Its motion therefore depends on the center of mass (CoM)
and the squared radius of gyration $k^2=I/m$, not on the total mass, and it rotates
about the CoM. This first-order model has the same structure as quasi-static
pushing with an ellipsoidal limit surface~\cite{Lynch1992}, with the CoM and
$k^2$ playing the roles of the center of friction and the torque-to-force
ratio. The effective pusher--object friction $\mu_{\mathrm{eff}}$, the
product of the two shape coefficients, is reported.

\subsection{Policy, World Model, and Planner}
The diffusion policy~\cite{Chi2025} and a residual multilayer-perceptron state WM, which predicts
the five-dimensional state (pusher position and object pose), were trained on
500 demonstrations collected without a payload and with frictionless contact
in an earlier version of the simulator, whose CoM lies 4.3~px from that of the
Center preset and whose $k^2$ is 1.48 times as large. The Center preset
with $\mu_{\mathrm{eff}}=0$ is called the \emph{nominal} physics. The model mismatch
there thus includes this physics gap besides the approximation error of the
network; the two are not separated. Both networks are frozen; the WM, trained with an 8-step
loss, is rolled out autoregressively. At each cycle the
policy samples $K=30$ candidates, spread about their mean by a factor of 2.0,
the WM predicts $H=15$ steps, and $L=9$ actions are executed, as in the evaluation code of GPC. The correction
takes 1.5~ms per cycle on a CPU, 0.3\% of a planning cycle. The task cost
$J$ is the summed distance between eight reference points of the block and of
the goal, as in GPC~\cite{Qi2026}. The estimator uses $\alpha=10$ and
$\sigma=10$~px. Feature scales come from WM predictions in a development
condition, without outcomes.

\subsection{Physics Conditions and Data Splits}
\begin{figure}[!t]
  \centering
  \includegraphics[width=0.95\columnwidth]{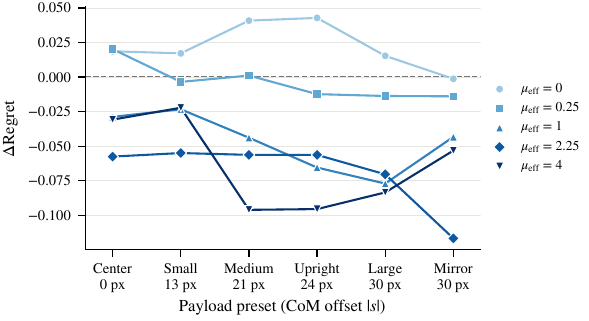}
  \caption{Regret advantage of \ours{} over \fixedcorr{} (27 par.) for each payload
  preset, ordered by CoM offset; one point per test condition, colored and
  joined by friction level. Negative values favor \ours.}
  \label{fig:factors}
\end{figure}
Six payload presets (Center, Small, Medium, Large, Mirror, Upright) shift the
CoM by 0--30~px and change $k^2$, and five friction levels
$\mu_{\mathrm{eff}}\in\{0,0.25,1,2.25,4\}$ give 30 conditions. Each condition
is evaluated on 160 episodes of at most 300 steps from distinct initial poses. All design decisions and
ablations used the \emph{development set}. The \emph{test set}
uses the same 30 conditions with new seeds and was run once with the configuration fixed in advance. The
forgetting factor $\lambda=0.996$ was chosen on the development set. The physics-switch runs
(Sec.~\ref{sec:res_switch}) use new seeds.

\subsection{Compared Methods}
\textbf{GPC} is GPC-RANK without correction~\cite{Qi2026}. The
\textbf{\fixedcorr} fixes $\bd$ to the value identified on 80 calibration
episodes of GPC in the nominal physics, with the regressor of \ours{} (27 par.) or the contact basis of \oursS{}
(4 par.). Two \textbf{generic corrections} are a constant offset ($B=I_3$),
which corresponds to additive residual feedback, and online fine-tuning of the
WM's last layer on a replay buffer of the executed chunks (Adam, learning rate
$10^{-4}$, three steps per cycle). Two \textbf{generic regressors} use the
estimator of \ours{} without contact geometry: the WM's predicted block
displacement (9 par.), or kinematic features of the same size as ours, namely
the pusher displacement, its start and end positions in the initial and the
predicted final block frame, and the predicted block displacement (27 par.).
All online methods
start from $\hat{\bd}_0=\boldsymbol{0}$ and are never reset.

\subsection{Metrics and Statistics}
The primary metric is the ranking regret~\eqref{eq:regret}, averaged over the
cycles of an episode, with the true outcomes of all candidates obtained by
branching the simulator for evaluation only. The maximum and the time-averaged coverage of the goal region are also
reported. Methods are paired on identical episodes;
paired differences are averaged within each condition, and 95\% confidence
intervals (CIs) are obtained by bootstrapping conditions. To relate a
difference to the friction or the CoM with the other factor controlled,
partial Spearman correlations over the 30 conditions are used. The true CoM
shift is written as $\boldsymbol s=\bdelta-\bdelta_\mathrm{nom}$ and the CoM offset as
$|\boldsymbol s|$.

\begin{figure}[!t]
  \centering
  \includegraphics[width=\columnwidth]{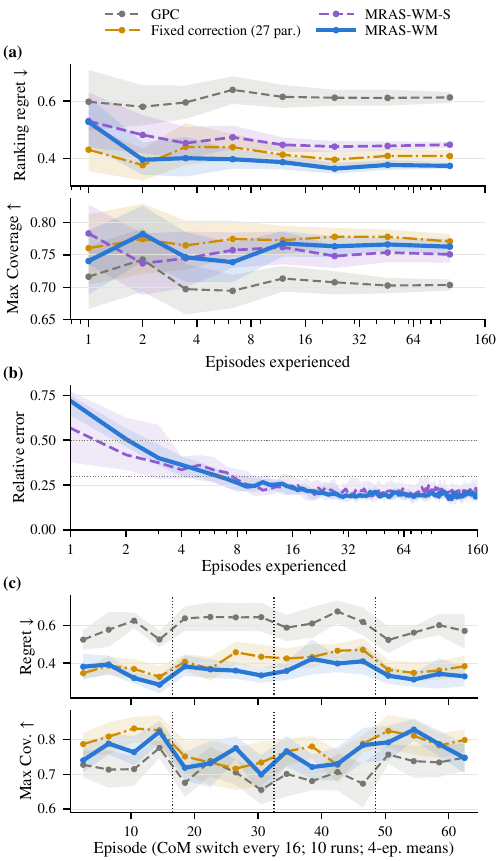}
  \caption{Acquisition, convergence, and tracking on the test set. (a)~Regret
  and maximum coverage over episodes; means over 30 conditions with 95\% bands.
  (b)~Relative error of the estimate to the least-squares fit on the true
  outcomes of all candidates; median and interquartile range.
  (c)~Regret and maximum coverage when the CoM switches every 16 episodes at
  $\mu_\mathrm{eff}=1$ (Center, Large, Mirror, Center); dotted lines mark the switches.}
  \label{fig:acq}
\end{figure}
\subsection{Real-Robot Setup}
\label{sec:setup_real}
A UR3e arm pushes a 3D-printed T-shaped block of 50~g, fitting in a
$120\times120$~mm square, with a cylindrical pusher of 15~mm diameter on a desk.
A RealSense D435i camera tracks the block and the pusher with AprilTags at
30~Hz, and position commands are sent at 10~Hz with $K=30$, $H=15$, and $L=8$, the
action horizon of the policy.
Because the measured pusher position lags the command by two steps, the WM is
fed the delayed commands. As in GPC~\cite{Qi2026}, the policy was trained on 100
expert demonstrations and the WM on these plus five 5-min exploration episodes,
all with a 50~g payload at the center of the block, the nominal physics. As in
simulation, the regressors use the tracked block pose and the known block
geometry.

The CoM and the friction are crossed: the nominal condition; the payload, as heavy
as the block, moved to the end of the bar (Fig.~\ref{fig:real_setup}c); a pusher
covered with 1.2~mm of silicone rubber (Shore A50) of the same 15~mm diameter, which raises the
pusher--block friction; and both. In each condition, GPC and \ours{} run 20 episodes each from the same
20 initial poses, one directly after the other, with the first method per pose
fixed in advance and balanced, so that slow changes of the setup affect both
methods alike; \ours{} starts from
$\hat{\bd}_0=\boldsymbol{0}$ and keeps its estimate within the condition. The
metrics are the maximum and the time-averaged coverage, the overlap of the
block with the goal divided by the goal area. The methods are paired by condition and initial pose, 80
pairs, with CIs from bootstrapping initial poses. The constants are those of the simulation in millimeters ($\rho=60$~mm/rad,
$\sigma=10$~mm, an 8~mm contact band). Twelve runs (GPC 8, \ours{} 4) were repeated because the pusher drifted
upward and lost contact with the block or the policy stalled near the initial
pose; with the first attempts instead, the gain in maximum coverage is $+0.144$
[$+0.085$, $+0.205$].

\section{Results}
\label{sec:results}

\subsection{Main Results on the Test Set}
\label{sec:res_main}
Table~\ref{tab:test} summarizes the test set. \ours{} lowered the ranking
regret of GPC from 0.612 to 0.377 (38\%), in all 30
conditions, and raised the maximum and the time-averaged coverage, the latter in
all 30 conditions. The \fixedcorr{} with
the same regressor already reached 0.409, so much of the ranking error of the
frozen WM comes from its model mismatch and is captured by the regressor. Without calibration, \ours{} ranked better still, in 23 of the 30
conditions, including all 18 with $\mu_\mathrm{eff}\ge1$, at a slightly lower maximum coverage
($-0.010$) and an equal time-averaged coverage ($+0.002$ [$-0.001$, $+0.006$]). It
also out-ranked \oursS{} everywhere.

\subsection{Effects of Friction and CoM Shifts}
\label{sec:res_factors}
The advantage of \ours{} over the calibrated correction grew with the friction
shift and, at a given friction level, with the CoM offset
(Fig.~\ref{fig:factors}): the partial correlations were $-0.86$ and $-0.59$,
both with CIs excluding zero. The CoM effect required shifted friction: at $\mu_\mathrm{eff}=0$ the
CoM shift raised the regret of neither GPC nor \fixedcorr{}, which left nothing
for the online estimate to remove, whereas at $\mu_\mathrm{eff}=1$ the regret
of \fixedcorr{} rose with the offset more than that of \ours{}. The difference in maximum coverage was related to
neither factor.

\subsection{Acquisition, Convergence, and Tracking}
\label{sec:res_switch}
Starting from zero (Fig.~\ref{fig:acq}a), \ours{} ranked worse than the
calibrated correction in the first episode and caught up by the second. The
relative error of the estimate (Fig.~\ref{fig:acq}b) fell to 0.36 after four
episodes and to about 0.20 from episode 32 on, a plateau due to forgetting. The parameters identified on $L$
steps also held at the horizon: identifying at $H$ instead changed the regret by
only 0.005.

When the CoM switched every 16 episodes (Fig.~\ref{fig:acq}c), the regret of
the calibrated correction rose within each segment, whereas that of \ours{}
stayed at 0.36, and \ours{} ranked better by 0.048 over the 16 episodes after
each switch. The
calibrated correction reached a higher maximum coverage, mostly in the first
four episodes after a switch. Forgetting made no significant difference for
\ours{}, but it let the read-out of \oursS{} follow the new CoM.

\subsection{Comparison with Other Corrections}
\label{sec:res_baselines}
The constant offset left the regret at the level of GPC although its estimate
was not zero: it shifts all predictions alike and cannot represent the
candidate-dependent error. Online fine-tuning of the WM lowered the regret only
to 0.550, at 47~ms per cycle against 1.5~ms. Regressors without the contact
geometry did not help either: with the WM's predicted displacement or with
kinematic features of the same size as ours, the regret stayed at that of GPC,
and even fitted in hindsight to the true outcomes they explained a median of
3\% and 9\% of the prediction error, against 42\% for ours. \ours{} beat these
four baselines in all 30 conditions on both metrics, so the gain comes from the
contact-geometric regressors, not from adding parameters.

The FeedbackWM code of its authors~\cite{An2026} was also run with a policy and
a WM trained for this Push-T setup; the results are therefore not comparable with
Table~\ref{tab:test}. In five conditions it did not significantly raise
the maximum coverage of its unguided policy at any of three guidance scales,
the strongest lowering it.

\begin{figure}[!t]
  \centering
  \includegraphics[width=\columnwidth,trim=0 21 0 21,clip]{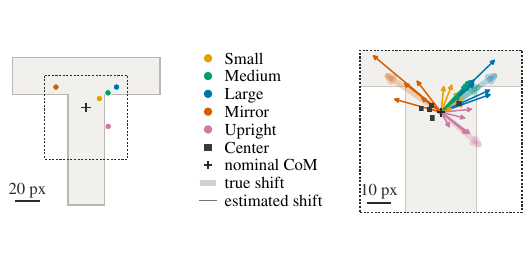}
  \caption{Read-out of \oursS{} after 160 test episodes. Left: nominal (+) and true
  CoM of each preset. Right: true shift (thick arrows) and estimated shifts for
  the five friction levels (thin), same scale; squares: Center (no shift).}
  \label{fig:interp}
\end{figure}
\subsection{Ablations}
\label{sec:res_ablation}
\begin{table}[!t]
\caption{Ablations on the Development Set\label{tab:abl}}
\centering
\footnotesize\setlength{\tabcolsep}{3pt}
\begin{tabular}{lccc}
\hline
Variant & $n$ & $\Delta$Regret [95\% CI] & Worse \\
\hline
\multicolumn{4}{l}{\ours{} (default $\lambda=0.996$; log replay)} \\
\quad Reset every 8 episodes          & 30 & $+0.038^*$ [$+0.037$, $+0.040$] & 30 \\
\quad Start from $\hat{\boldsymbol d}_\mathrm{cal}$ & 30 & $-0.0008^*$ [$-0.0009$, $-0.0006$] & 1 \\
\quad No forgetting ($\lambda=1$)     & 30 & $-0.008^*$ [$-0.009$, $-0.006$] & 0 \\
\hline
\multicolumn{4}{l}{\oursS{} (default $\lambda=0.996$; closed loop)} \\
\quad Reset every 8 episodes          & 6  & $+0.025^*$ [$+0.018$, $+0.032$] & 6 \\
\quad No rotation-center terms        & 30 & $+0.006^*$ [$+3{\times}10^{-6}$, $+0.011$] & 19 \\
\quad Start from $\hat{\boldsymbol d}_\mathrm{cal}$ & 6  & $-0.004$ [$-0.010$, $+0.001$] & 2 \\
\hline
\end{tabular}
\par\vspace{2pt}
\parbox{\columnwidth}{\footnotesize $\Delta$ = variant $-$ default (positive: worse). Worse: conditions with larger
regret; $^*$: 95\% CI excludes 0. \ours{} rows re-rank logged GPC states;
\oursS{} rows are closed loop. $n=6$: Center and Large at
$\mu_\mathrm{eff}\in\{0,1,4\}$; $\hat{\boldsymbol d}_\mathrm{cal}$: calibrated value.}
\end{table}

Table~\ref{tab:abl} summarizes the design choices on the development set. Never
resetting the estimator mattered most for both regressors, and starting from the
calibrated value helped only the first episode, so calibration data are not
needed. Forgetting slightly raised the regret of \ours{} under constant physics,
and $\lambda$ between 0.99 and 1 changed it by at most 0.010; it is kept because
it lets \oursS{} follow a change of the CoM. The rotation-center terms changed
the regret of \oursS{} only slightly and serve interpretation. Varying $\alpha$,
$\sigma$, or the feature scales changed the regret by at most 0.008.

\subsection{Physical Interpretation of the Structured Variant}
\label{sec:res_interp}
The rotation-center coefficients of \oursS{} tracked the CoM ($R^2$ of 0.85 and
0.70 along $x$ and $y$, not explained by friction), and the
read-out~\eqref{eq:readout_shift} recovered its direction (Fig.~\ref{fig:interp}),
within $30^\circ$ in 22 of the 25 shifted conditions (median $13^\circ$). The
parameters of \ours{} mix the model mismatch with the physics shift and have no
such reading.

\subsection{Real-Robot Experiments}
\label{sec:res_real}
\begin{table}[!t]
\caption{Real-Robot Results\label{tab:real}}
\centering
\footnotesize\setlength{\tabcolsep}{2.5pt}
\begin{tabular}{lcccccc}
\hline
 & \multicolumn{3}{c}{Max cov.$\uparrow$} & \multicolumn{3}{c}{Time-avg.\ cov.$\uparrow$} \\
\cmidrule(lr){2-4}\cmidrule(lr){5-7}
Condition & GPC & \ours{} & $\Delta$ & GPC & \ours{} & $\Delta$ \\
\hline
Nominal          & 0.708 & \textbf{0.880} & $+0.172^*$ & 0.497 & \textbf{0.627} & $+0.130^*$ \\
CoM offset       & 0.721 & \textbf{0.820} & $+0.099^*$ & 0.397 & \textbf{0.517} & $+0.120^*$ \\
Rubber           & 0.666 & \textbf{0.754} & $+0.088$ & 0.456 & \textbf{0.548} & $+0.092^*$ \\
Both             & 0.691 & \textbf{0.790} & $+0.099^*$ & 0.409 & \textbf{0.522} & $+0.113^*$ \\
\hline
All              & 0.696 & \textbf{0.811} & $+0.115^*$ & 0.440 & \textbf{0.554} & $+0.114^*$ \\
\hline
\end{tabular}
\par\vspace{2pt}
\parbox{\columnwidth}{\footnotesize 20 poses per condition. $\Delta$ = \ours{} $-$ GPC; $^*$: 95\% CI excl.\ 0.}
\end{table}

\begin{figure}[!t]
  \centering
  \includegraphics[width=\columnwidth]{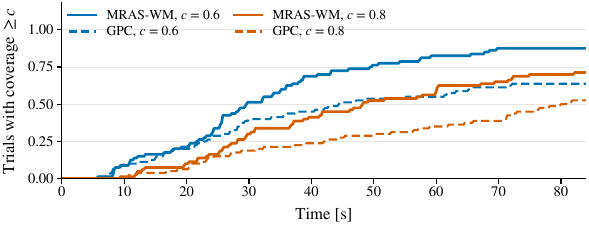}
  \caption{Fraction of robot trials reaching coverage $c$ over time (80 pairs).}
  \label{fig:reach}
\end{figure}

Table~\ref{tab:real} summarizes the robot experiments; the supplementary
video shows example runs. Over the 80 pairs,
\ours{} raised the maximum coverage of GPC from 0.696 to 0.811 and the episodes reaching a coverage of 0.95 from
3 to 14. Averaged over time, the coverage rose from 0.440 to 0.554
($+0.114$ [$+0.075$, $+0.154$]), significantly in all four conditions, and more
trials reached high coverage within the same time, with the gap opening after
about 30~s (Fig.~\ref{fig:reach}). The gain was
positive in all four conditions and significant in three; with the
rubber-covered pusher alone its CI included zero. It was largest without a
shift: as in simulation, much of the improvement corrects the WM's model
mismatch.

\section{Discussion and Limitations}
\label{sec:discussion}
\textbf{Where online correction pays off.} Most of the improvement over GPC
corrects the model mismatch of the frozen WM, which a correction calibrated once
in the nominal physics also captures, at the cost of calibration runs with known
physics (80 episodes here). What a fixed value cannot capture is the physics
shift itself; this is why the advantage of \ours{} over that correction grows
with the shift, persists after physics switches, and is small without a shift.

\textbf{Physically structured representations.} In bilateral control,
impedance-based reformulation enables compact representation~\cite{Nozaki2019}
and prediction~\cite{Hangai2021} of physical interaction data. \oursS{}
similarly exploits physical structure to obtain a compact prediction-error
model with interpretable parameters, for action ranking rather than
communication.

\textbf{Ranking and task performance.} \ours{} ranked better than the
calibrated correction yet reached a slightly lower maximum coverage. The gap persisted after adaptation. Within an
episode, the regret explained little of the coverage for any method (Spearman
correlation of about $-0.2$): the regret measures a candidate's cost at the horizon, not
its contribution to the eventual coverage. A similar gap between prediction
error and task success was reported for residual adaptation of a latent
WM~\cite{Suliga2026}, which learns one correction per physics setting; its
correction for a CoM shift lowered the success in the nominal physics. \ours{}
keeps one estimator, never reset: when the CoM returned to the nominal value,
its regret was as low as before the switches (Fig.~\ref{fig:acq}c).

\textbf{Guarantees and scope.} The world-frame regressor of \ours{} is not
equivariant to rotations, and we used one goal pose; expressing features and
error in the object frame at the start of the chunk lowered the regret by 0.010
in a development-set replay. We give no closed-loop guarantee, because the
selection determines the excitation, which was sufficient in all our
conditions. The evaluation covers one task and one object shape, with a first-order
contact model in simulation, and the regressors require the object pose as a
state and the object geometry; a latent WM would need a decoded pose. On the
robot, the gain over GPC was smallest under the shifts and the calibrated
correction was not run, so the benefit due to the shift itself was shown only
in simulation; the rubber also softens the contact.

\section{Conclusion}
Predictive action selection with a frozen WM ranks candidates wrongly when model
mismatch and physics shifts bias its predictions, and only the executed candidate
reveals its outcome. We proposed MRAS-WM, which casts this selection as a model
reference adaptive system whose parameters, shared by all candidates, are
identified online by RLS from executed outcomes. In simulated pushing, it lowered
the ranking regret of GPC in all 30 conditions, mostly by correcting the model
mismatch of the WM, and, without calibration, ranked
better than a calibrated correction, more so under larger shifts. On a UR3e
robot, it raised the maximum coverage of GPC and brought more trials to high
coverage within the same time. Outperforming a calibrated correction on the
robot, and regressors for other tasks and latent WMs, remain to be shown.

\bibliographystyle{IEEEtran}
\bibliography{refs}

\end{document}